\documentclass[11pt]{article}
\usepackage[letterpaper,margin=1in]{geometry}
\usepackage[T1]{fontenc}
\usepackage{times}
\usepackage{amsmath,amssymb}
\usepackage{graphicx}
\usepackage{booktabs}
\usepackage{array}
\usepackage{cite}
\usepackage{algorithm}
\usepackage{algpseudocode}
\usepackage[font=small,labelfont=bf]{caption}
\usepackage{url}
\algtext*{EndFor}
\algtext*{EndWhile}
\algtext*{EndIf}
\newcommand{\pio}{$\pi_{0.5}$}
\let\footnotesize\small
\let\listofreferences\thebibliography
\renewcommand{\thebibliography}[1]{\listofreferences{#1}\small\setlength{\itemsep}{2pt}\setlength{\parsep}{0pt}}

\begin{document}

\title{A Budget-Adaptive Deployment Framework for On-Device Vision-Language-Action Models with Mixed Precision}

\author{\begin{tabular}[t]{c}
Seongjin Yun\qquad Seungtae Hong\thanks{S. Hong is also with the Artificial Intelligence program, University of Science and Technology (UST), Daejeon, Republic of Korea. Corresponding author: Seungtae Hong.}\qquad Jeong-Si Kim\\[6pt]
{\small On-Device System Software Research Section, Physical AI Platform Research Division,}\\ {\small Physical AI Research Laboratory, Electronics and Telecommunications Research Institute (ETRI),}\\ {\small Daejeon 34129, Republic of Korea}\\[2pt] {\small \{yun38, sthong, sikim00\}@etri.re.kr}
\end{tabular}}
\date{}

\maketitle

\begin{abstract}
As a software-defined mobile robot changes its mission, the memory budget for its vision-language-action policy changes. The policy should lose little success rate at any budget while its inference time should not change. However, the precision of the action module often follows a fixed rule although the suitable rule depends on the budget and the location of the sensitive layers in each policy. To address this problem, we propose a framework that co-designs bit allocation and on-device runtime for both requirements. The allocation needs no such rule and reserves memory for the layers with the largest first-order contribution to the error of the executed actions. The framework loses success rate later and less on average than prior allocations as the budget tightens. Its mean loss over three models at 3 bits is 4 percentage points on LIBERO-Plus and less than half the loss of the best prior allocation. Module-level rules can be harmless in one policy but cost another up to 56 points at a tight budget. The runtime executes every configuration on Jetson AGX Orin with a consistent latency. The policy can thus adapt to the budget of a new mission with nearly the same inference time.
\end{abstract}


\section{Introduction}
\label{sec:intro}
Embodied systems such as vehicles~\cite{pan2024toward} and mobile robots~\cite{park2025sdr} are becoming software-defined by separating their functions from the hardware. Since their growing autonomy extends one system to more environments and missions~\cite{peldszus2025reconf}, the system is reconfigured for each mission by changing its software. A vision-language-action (VLA) model takes its task from an instruction~\cite{openvlaoft,pi05} and can remain the policy in every mission. It shares the fixed memory of the onboard computer with the other functions of the mission~\cite{pohland2026offload}. A mobile manipulator can survey a building with SLAM and path planning in one mission and search for small objects with object detection and a speech interface in the next. The system configuration for each mission defines its functions and the memory budget for the policy. A changing budget places two requirements on the policy. It should lose as little success rate as possible at every budget. Its inference time should not change with the budget because robot control requires predictable timing~\cite{embodiedcpp}.

The weights of the policy take gigabytes. They can release memory in one mission and reclaim it in the next because they tolerate a lower precision. Uniform precision offers only a few memory sizes while mixed precision can meet any budget by assigning the bit-widths according to the quantization sensitivity of the layers~\cite{hawqv2,higgs}. A few layers can cause most of the loss in success rate. In GR00T N1.7~\cite{gr00t}, moving bits from six layers of the action-generating diffusion transformer to one language layer and the action encoder raises the success rate from 28\% to 70\% at the same memory. A tight budget should therefore reserve memory for such layers in any module. The question is how a VLA policy can retain both its success rate and its inference time while the memory budget changes.

The existing works address parts of this problem. The precision of the action module often follows a module-level rule even if the layers are scored by their sensitivity~\cite{qvla,sacq,actquant}. The suitable rule has to be found again for every model and budget because action modules with the same function can differ in sensitivity~\cite{vlaquantbench} and the memory reserved by a rule leaves fewer bits for the other layers at a tighter budget. The inference time of some runtimes also changes with the bit-widths~\cite{voltron,interquant}. The number of actions that the robot can execute per inference then has to be decided again for every budget because the inference time bounds it~\cite{black2025rtc}. A policy under a changing budget therefore requires an allocation across the layers of different modules for any budget and a runtime with an inference time independent of this allocation.

We propose a budget-adaptive deployment framework that co-designs the allocation and the runtime. An optimizer scores each layer by the error that its quantization adds to the executed actions and compares the layers of different modules by this measure. A first-order approximation estimates this error for every layer and bit-width from gradients of the original policy. The allocation for any budget then requires no new measurement. The direction of the error also allows an optional refinement for a single task at a tight budget. The on-device runtime executes every configuration with nearly the same latency by unpacking every bit-width in the registers of the same multiplication. It derives the weights of most bit-widths from one 8-bit copy and the optimizer computes their error. The policy releases memory when the budget shrinks and regains precision when it grows while its inference time remains consistent.

We make three contributions.
\begin{itemize}
\item We derive from the original models alone that action modules with the same function can require different precision due to the magnitude of their residual updates.
\item We allocate the bits across the layers of different modules by the first-order error at the executed actions so that no rule has to be found for each model and budget.
\item We co-design an on-device runtime that reproduces the actions of every configuration within its memory and with a consistent inference time.
\end{itemize}

Section~\ref{sec:motivation} presents the motivation and characterizes three VLA models. Section~\ref{sec:related} reviews the related works. Section~\ref{sec:method} describes the proposed framework and Section~\ref{sec:eval} evaluates it. Section~\ref{sec:discussion} discusses the implications and the limitations. Section~\ref{sec:conclusion} concludes.

\section{Motivation}
\label{sec:motivation}

\subsection{Memory Budget}
\label{sec:budget}
The memory budget for the policy changes with the mission. The policy of the mobile manipulator opens doors and clears the way during the survey and picks up small objects for people in the next mission. It serves both missions with the same weights because it takes its task from an instruction. The system configuration bounds the memory of each function for a mission as the AUTOSAR Adaptive Platform already does for the processes in a vehicle~\cite{autosar_em}. The other functions therefore affect the memory of the policy only through the budget assigned to it. A fixed bit-width configuration for the smallest budget would limit the policy to the success rate of this budget in every mission.

Mixed precision can follow such a changing budget with the weights of one trained model. Models are released in a few sizes and uniform precision offers only a few more because a budget between two bit-widths can hold only the lower one. Mixed precision can meet any budget above that of the lowest bit-width by selecting the bit-width of each layer. It can also outperform uniform precision at the same memory because the layers differ in quantization sensitivity~\cite{hawqv2}. Two configurations of the same model differ only in the bit-widths of some layers. A new budget therefore changes only these layers.

\subsection{Problem Definition}
\label{sec:problem}

A configuration $\mathbf{b}$ assigns a bit-width $b_l$ to each layer $l$ of the language model and the action modules. A layer is a transformer layer or a linear module outside the transformer layers, such as a projection of the actions. All its weight matrices share one bit-width. A module is too coarse as the unit of the allocation because its layers differ in sensitivity. A channel is too fine because mixed bit-widths within one matrix multiplication make the threads of the GPU execute different instructions. The runtime can also free and load a layer as a whole. The memory $M(\mathbf{b})$ of a configuration is the size of these weights at their bit-widths. The scales and zero-points of the quantization, the vision encoder, the activations, and the buffers of the runtime require further memory that hardly depends on the configuration. The budget $B$ for the weights is the memory assigned to the policy minus this further memory. Only the bit-widths are free because the same stored weights have to serve every budget.

The allocation should lower the success rate as little as possible within this budget. The success rate cannot serve as the objective because every candidate would require closed-loop runs. We therefore minimize the deviation of the quantized policy from the original policy at the executed actions. A language model selects a token from its output and hides every error that leaves the order of the tokens unchanged. A VLA policy instead executes its continuous output including the error. A policy with action chunking~\cite{openvlaoft} outputs a chunk of continuous actions at a state $s$ and executes the actions within its execution horizon before the next inference. Since the controller integrates the delta commands of these actions, an error in them remains in the pose of the robot until the next inference can correct it. Let $\mathbf{e}_t$ denote the difference between the delta commands of the quantized and the original policy at the $t$-th executed step. The accumulated action error $\mathbf{E}$ is the sum of $\mathbf{e}_t$ over the executed steps as in Eq.~\eqref{eq:acc}.
\begin{equation}
  \mathbf{E} = \sum_{t} \mathbf{e}_t
  \label{eq:acc}
\end{equation}
Errors of opposite directions cancel in $\mathbf{E}$. The position and the rotation are combined in one norm after a normalization by the standard deviation of their accumulated value in the original policy. This deviation is the square root of the variance over the training frames summed over the three axes. The objective is the mean $\lVert \mathbf{E} \rVert$ over calibration states.

A changing budget also places three requirements on the runtime. The weights should occupy no more than $M(\mathbf{b})$ plus the scales of their quantization groups. The runtime should reproduce the actions of the quantized policy. The inference latency should not depend on the bit-widths because a new budget should not affect the timing of the application.

\subsection{Characterization}
\label{sec:charac}
\begin{figure}[t]
\centering
\includegraphics[width=\textwidth,alt={Three bar charts, one for each model, of the contribution of every layer to the action error at 2 bits. Language layers and other layers have different shades of blue. A few bars are much higher than the rest in OpenVLA-OFT and GR00T N1.7. Labels name the second language layer and the output layer of the head in OpenVLA-OFT and the third language layer and the action encoder in GR00T N1.7.}]{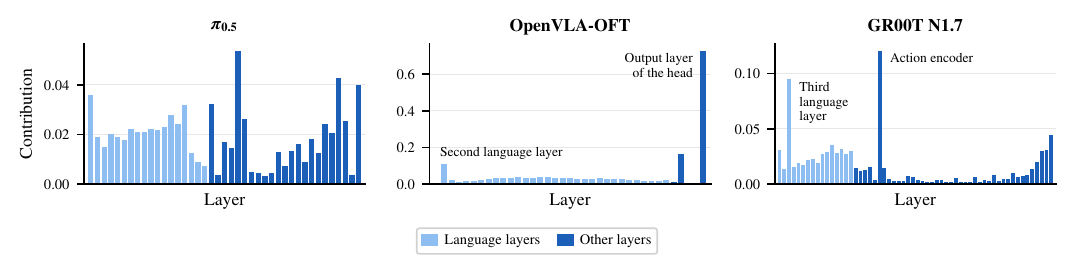}
\caption{Estimated contribution of each layer to the action error at 2 bits.}
\label{fig:layers}
\end{figure}

VLA models generate their actions in different ways. OpenVLA-OFT reads the whole chunk from the language model through a small regression head. \pio{} generates it over several denoising steps with an action expert and GR00T N1.7 with a diffusion transformer. The accumulated error of Eq.~\eqref{eq:acc} is defined in the same way for all of them. The contribution to this error therefore serves as the sensitivity measure for all layers. Let $\Delta\mathbf{W}_{l,b}$ denote the error of the weights of layer $l$ quantized to $b$ bits. The contribution $\mathbf{v}_{l,b}$ is approximated to first order in this weight error as in Eq.~\eqref{eq:contrib}.
\begin{equation}
  \mathbf{v}_{l,b} = \frac{\partial \mathbf{E}}{\partial \mathbf{W}_l} \, \Delta\mathbf{W}_{l,b}
  \label{eq:contrib}
\end{equation}
The Jacobian $\partial \mathbf{E} / \partial \mathbf{W}_l$ is taken at the weights before the quantization and covers all denoising steps. Table~\ref{tab:shares} gives the share of each part in the sum of the squared contributions at 2 bits for the truncation of an 8-bit copy~\cite{matgptq} and for HQQ~\cite{hqq}. The action expert of \pio{} contributes more to the error than its share of the weights. The diffusion transformer of GR00T N1.7 has the same function but contributes only a few percent with half of the weights. The most sensitive layers in Fig.~\ref{fig:layers} are the third language layer and the action encoder in GR00T N1.7 and the output layer of the action head in OpenVLA-OFT. The sensitivity thus follows neither the function nor the memory of a module. The existing works also indicate this~\cite{vlaquantbench,khatri2026where}.

\begin{table}[t]
\caption{Share of the Weights and of the Estimated Action Error (\%)}
\label{tab:shares}
\centering
\small
\setlength{\tabcolsep}{6pt}
\begin{tabular}{@{}llrrr@{}}
\toprule
 & & & \multicolumn{2}{c}{Action error} \\
\cmidrule(l){4-5}
Model & Part & Weights & Truncation & HQQ \\
\midrule
\pio{} & Language model & 81.3 & 42.5 & 51.1 \\
 & Action expert, first 12 layers & 12.3 & 23.0 & 8.4 \\
 & Action expert, last 6 layers & 6.1 & 19.9 & 22.6 \\
 & Action projections & $<$0.1 & 13.1 & 17.4 \\
 & Other modules & 0.2 & 1.5 & 0.5 \\
\midrule
OpenVLA-OFT & Language model & 97.5 & 5.8 & 8.5 \\
 & Action head, output layer & $<$0.1 & 89.6 & 84.7 \\
 & Action head, other layers & 2.3 & 4.5 & 6.8 \\
 & Proprioception projector & 0.3 & $<$0.1 & $<$0.1 \\
\midrule
GR00T N1.7 & Language layers, first 4 & 9.6 & 26.6 & 40.7 \\
 & Language layers, other 12 & 28.7 & 21.1 & 29.1 \\
 & Diffusion transformer & 51.3 & 3.1 & 4.3 \\
 & Self-attention on the features & 9.6 & 1.9 & 3.1 \\
 & Action encoder and decoder & 0.4 & 42.1 & 20.6 \\
 & Other modules & 0.5 & 5.3 & 2.2 \\
\bottomrule
\end{tabular}
\end{table}

The residual stream explains these differences. Each transformer layer adds an update to this stream~\cite{chen2026why} and the later layers normalize the whole stream. The error of a small update is thus diluted even at a low precision. The magnitude of the updates has been used to select the precision of the activations in language models~\cite{phasequant}. The updates of the action expert in \pio{} and of the diffusion transformer in GR00T N1.7 have the same relative error of about 19\% with HQQ at 2 bits. However, the updates of the action expert are 1.5 times as large relative to the stream as the updates of the language model while the updates of the diffusion transformer are only 0.3 times as large. Action modules with the same function can therefore require different precision. The stream does not dilute the error of a few layers. The second language layer of OpenVLA-OFT and the third of GR00T N1.7 produce massive activations~\cite{sun2024massive} and increase the mean square of the stream by more than 400 times. No later update reaches this magnitude. The input and output projections of the actions lie outside the stream and their error is not diluted either.

The contributions also give an estimate of the precision that each module requires. Each additional bit about halves the contribution of a layer because the quantization step halves. The sum of the squared contributions is minimal when the last bit of every layer removes the same squared error per unit of memory~\cite{zhou2018adaptive}. The difference $\Delta b$ between the average bit-widths of two modules should thus follow Eq.~\eqref{eq:bits} with the ratio $r$ of their squared errors per weight.
\begin{equation}
  \Delta b \approx \frac{1}{2} \log_2 r
  \label{eq:bits}
\end{equation}
The shares of Table~\ref{tab:shares} for the truncation yield 1.1 more bits for the action expert of \pio{} than for the language model but 2.2 fewer bits for the diffusion transformer of GR00T N1.7. They yield 2.5 more bits for the action head of OpenVLA-OFT, even without the output layer. HQQ leads to the same signs. The original models alone thus indicate that no module-level rule with a fixed difference suits all three.

\section{Related Work}
\label{sec:related}

The changing budget of Section~\ref{sec:budget} and the differences between the models in Section~\ref{sec:charac} motivate a review of the methods that select the precision of a layer and of the runtimes that execute it.

\subsection{Mixed-Precision Quantization}
Quantization methods such as HQQ~\cite{hqq} determine the quantized weights of a layer at a given bit-width. Joint coding of several weights as in QTIP~\cite{qtip} loses less accuracy than scalar quantization at 2 bits. However, few kernels support its more complex codes~\cite{higgs}. Mixed-precision quantization selects the bit-width itself. HAWQ-V2~\cite{hawqv2} scores each layer by the Hessian of the training loss. Dhiman~\cite{dhiman2026compression} multiplies the Jacobian of the logits of image classifiers by the error of the weights and solves the allocation problem for a budget. It can refine this allocation with the error signs.

Methods for language models define their scores on the language model itself. HIGGS~\cite{higgs} relates the increase of the perplexity to a weighted sum of the squared relative errors of the weights of the layers. GAMMA~\cite{gamma} learns the scores of the weight matrices once from the hidden states and then solves the allocation problem for any memory budget. DepthQuant~\cite{depthquant} ranks the changes of precision by the response one layer deeper and then moves bits between the layers by the change at the output. TAQ~\cite{taq} assigns higher precision to the layers relevant to a target task based on their hidden states or outputs. A VLA model shares the transformer backbone with language models but also contains layers that generate the actions. These scores do not cover the action layers. The precision of these layers then has to follow a rule.

\subsection{Quantization of VLA Models}
\label{sec:vlaquant}
\begin{table}[t]
\caption{Mixed-Precision Allocation Methods}
\label{tab:prior}
\centering
\small
\setlength{\tabcolsep}{6pt}
\begin{tabular}{@{}lllll@{}}
\toprule
Method & Unit & Budget & Score & Action module \\
\midrule
HIGGS~\cite{higgs} & Matrix & Any & Perplexity & Not covered \\
ActQuant~\cite{actquant} & Matrix & Any & Dependence & 16 bits \\
SACQ~\cite{sacq} & Matrix & Any & Action error & Balanced or 16 bits \\
AGQ~\cite{agq} & Matrix & Any & Action error & Not covered \\
Mix-QVLA~\cite{mixqvla} & Matrix & Any & Task evidence & By score \\
QVLA~\cite{qvla} & Channel & Any & Action change & 16 bits \\
\midrule
ActTune~\cite{acttune} & Matrix & 4 bits & Action error & By score or 16 bits \\
DA-PTQ~\cite{daptq} & Matrix & Fixed share & Loss gradient & Only this module \\
EASE~\cite{ease} & Matrix & Fixed share & Motion error & Only this module \\
QbD-VLA~\cite{qbdvla} & Group & None & Success rate & By score \\
\midrule
Ours & Layer & Any & Action error & By score \\
\bottomrule
\end{tabular}
\end{table}
Mixed-precision weights at an average of 4 bits over the backbone preserve the success rate of VLA models~\cite{qvla}. Scalar quantizers with fewer than 4 bits often lower the success rate~\cite{actquant}. Vector quantizers~\cite{qitl,sacq} or tuning against the original policy~\cite{sacq} reduce this loss. The code of a weight and the bit-width of a layer are complementary decisions. We address the bit-width. VLAQuantBench~\cite{vlaquantbench} quantizes the weights and activations of one module at a time and finds that the most sensitive module differs between VLA models. Khatri and Daneshyari~\cite{khatri2026where} trace the failure of a policy with 4-bit per-channel quantization to one layer. It is the output layer in OpenVLA-OFT and a layer of the timestep embedding in Cosmos Policy. QuantVLA~\cite{quantvla} finds the action module fragile with 4-bit weights and 8-bit activations, most clearly in \pio{}.

One class of methods scores the layers on recorded observations. QVLA~\cite{qvla} scores a channel by the change of the action of a single step. ActQuant~\cite{actquant} scores a weight matrix by the dependence between its activations and the actions. SACQ~\cite{sacq} and AGQ~\cite{agq} use the error of the decoded actions. Mix-QVLA~\cite{mixqvla} scores a layer by the distortion of the task evidence inside the policy. QuantWAMs~\cite{quantwams} ranks the layers of the video and action modules of world action models together by the training loss and raises a fixed share of them from 4 to 8 bits. QVLA compares the scores across all modules but allocates the bits only within the vision encoder and the language model. AGQ gives these two parts separate budgets.

The bits of the action module still often come from a rule. QVLA and ActQuant keep the action head at 16 bits. DA-PTQ~\cite{daptq} allocates the bits only within it. SACQ balances the average bit-width of the action module with that of the language model in GR00T N1.7 but does not quantize this module in OpenVLA-OFT. The rule itself changes with the model. SACQ balances the two parts to compress neither much more than the other. ActQuant protects the action head because it is small and sensitive. This reason applies to the head of OpenVLA-OFT but not to the diffusion transformer of GR00T N1.7. ActQuant and SACQ count their budgets over a part of the layers and leave out the memory of the others. The same protection takes bits from the other layers once the budget covers all of them, leaving too few for the sensitive ones.

A second class looks beyond a single action. QVLA defines an error accumulated over an episode but uses it only to validate its allocation. DA-PTQ also defines an accumulated error but ranks the layers by the gradient of a loss at a single step. ActTune~\cite{acttune} weights the error of each matrix by the Jacobian of the executed actions and covers the action expert of \pio{}. It scores each matrix by the magnitude of this error and is reported only at an average of 4 bits. The concurrent work EASE~\cite{ease} is the closest to our measure. It composes the errors of the executed steps with their signs into a displacement of the end effector and ranks the layers by the gradient of its cost. The ranking covers only the action module and keeps a fixed share of its layers in BF16 and the others at 4 bits.

A third class relies on the quantized policy in closed loop. QbD-VLA~\cite{qbdvla} searches for a configuration by its success rate. This search takes hundreds of episodes for each model and is limited by a minimum success rate instead of a budget. Chen et al.~\cite{qitl} calibrate a 2-bit model on states from the rollouts of the quantized policy.

Several works report limits of the action error. QbD-VLA compares three sensitivity-based allocations of weight and activation bits on four VLA models. Each of them fails in at least one model. The one by the action error fails in \pio{}. VLAQuantBench finds in the action expert of this model that the errors of two groups of layers interact strongly under uncalibrated 4-bit activations but hardly under 4-bit weights alone~\cite{vlaquantbench}. LoopQ~\cite{loopq} uses the closed loop for evaluation and reports that the action error on held-out frames does not predict the success rate across quantizers at 4 and 8 bits. These reports concern quantized activations or a comparison across quantizers. We instead quantize only the weights and use one quantization method for all allocations.

Table~\ref{tab:prior} compares the methods closest to our problem. Most of them handle the action module by a separate rule. The framework applies one sensitivity measure to every layer.

\subsection{Inference Runtimes}
An allocation across the modules is useful only if a runtime can execute it and change it with the budget. Inference engines such as TensorRT Edge-LLM~\cite{edgellm} and llama.cpp~\cite{llamacpp} execute models with quantized weights on embedded devices. They fix the format of the weights when the model is converted or the engine is built. llama.cpp can mix formats across tensors and choose them for a target size but sets the mix when the file is quantized. vla.cpp~\cite{vlacpp} brings this approach to VLA models on Jetson boards. Its evaluation covers weights of 4 bits or more and ternary values from training. It keeps the action expert of \pio{} in floating point or at one bit-width as a whole. The runtime of ActQuant~\cite{actquant} runs a VLA model with formats that are also set in advance. Chen et al.~\cite{qitl} decode the 2-bit weights of a VLA model in their kernels. AGQ~\cite{agq} reports nearly the same latency from 1.5 to 4 bits for the vision encoder and the language model on a desktop GPU. InterQuant~\cite{interquant} runs \pio{} with one bit-width of 2 to 4 bits for all layers on a Jetson AGX Orin. Its latency grows with the bit-width.

Other systems change the size of a model at run time. They differ in the replaced part and in the memory for it. NestQuant~\cite{nestquant} stores the lower bits of a network apart and loads them when it switches from the lower to the higher of two bit-widths. DynaMIX~\cite{dynamix} raises the most sensitive layers of convolutional networks from INT8 to FP32 as the running applications change and keeps the INT8 model in memory. FlexQuant~\cite{flexquant} replaces single modules of a language model by versions with fewer or more bits as the memory shared with other applications fluctuates. Its memory exceeds the model by at most one layer during a swap. MorphServe~\cite{morphserve} swaps layers of a served model for quantized ones under load and restores them afterwards. It keeps every variant in the host memory although an embedded device shares this memory with its GPU. BitStack~\cite{bitstack} decomposes the weights of a language model into residual blocks of about one bit per weight and loads or drops blocks as the available memory changes. Voltron~\cite{voltron} updates only the layers of a language model with a changed precision. ActTune~\cite{acttune} switches two weight matrices of a VLA model before each call to reduce energy and keeps their alternatives in memory under a fixed budget. Huang et al.~\cite{huang2025ondemand} load on vehicles only the blocks of a vision-language model that differ between two tasks.

A third line of work serves several bit-widths from one copy of the weights. Any-Precision LLM~\cite{anyprecision} keeps such a copy at the highest bit-width in memory and reads fewer bits from it. MatGPTQ~\cite{matgptq} stores the codes of an 8-bit model as groups of bit planes. Its kernel decodes 2, 3, 4, 6, or 8 bits from them. The first version of MatGPTQ also searches for the bit-width of each layer under a memory budget. It either loads the bits of one bit-width alone or keeps the whole 8-bit model in memory to change the bit-width at run time.

Most allocation methods provide only a configuration while embedded engines take it as given. DynaMIX, FlexQuant, MorphServe, BitStack, and Voltron decide the configuration and also replace layers or parts of them at run time like our runtime. The execution time in Voltron changes with the precision. The device therefore has to search under a memory and a latency constraint together. Our runtime avoids this search by unpacking every bit-width in the registers of the same FP16 multiplication.

\section{Proposed Framework}
\label{sec:method}

\subsection{Overview}
\label{sec:overview}
\begin{figure}[t]
\centering
\includegraphics[width=\textwidth,alt={Block diagram with a server on the left and a software-defined mobile robot on the right. On the server, the robot management gives memory budgets to the optimizer. The optimizer takes the VLA model, training frames, and a quantizer, estimates the action error, allocates the bit-widths, and optionally reallocates them with the states of a task. The server sends the memory budget, the configurations, and the quantized weights to the robot. On the robot, the VLA policy and the other functions are at the top, the runtime is in the middle, and the onboard computer, the sensors, and the actuators are at the bottom. The runtime consists of a configuration switch, a weight store, and the policy inference with the resident weights and the mixed-precision kernels. It receives the observation from the sensors and sends the actions to the actuators.}]{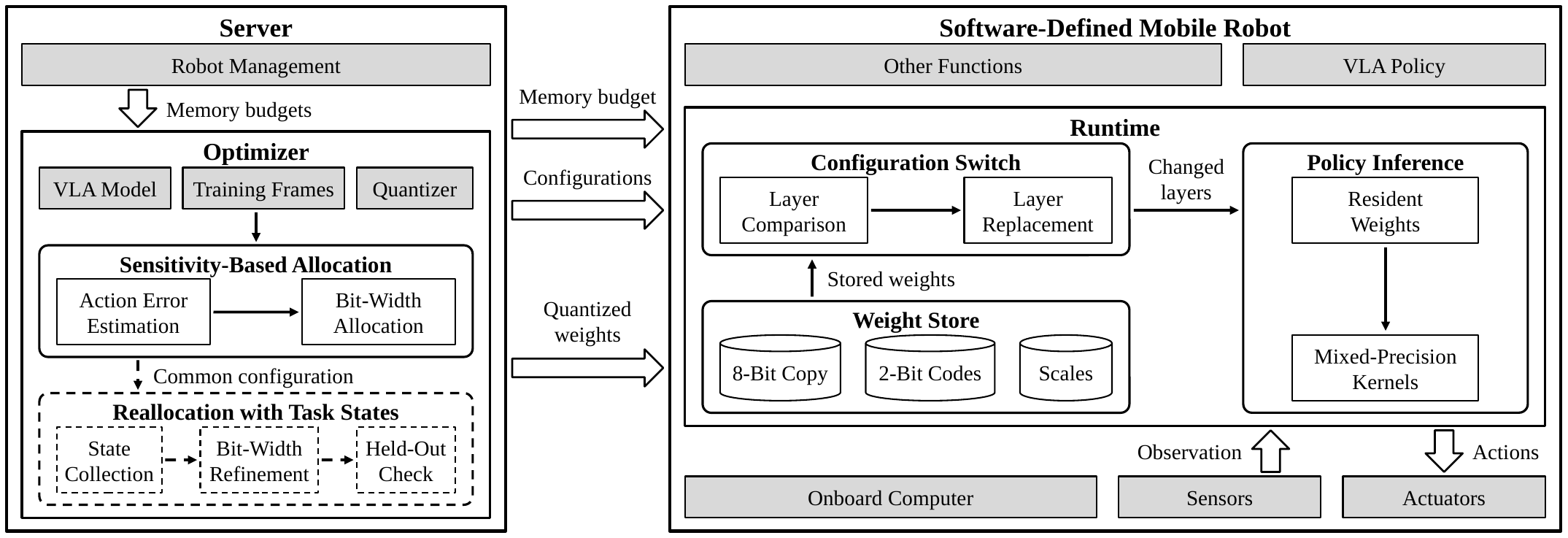}
\caption{Overview of the proposed framework.}
\label{fig:overview}
\end{figure}
Fig.~\ref{fig:overview} shows the architecture of the proposed framework. It consists of the optimizer on a server and the runtime on the device. The optimizer receives the original model, a quantization method, frames of the training demonstrations, and the memory budgets of the robot management. It outputs one common configuration for all tasks at each budget. The server can also run the original policy on a task to refine the configuration with the visited states. The server installs the quantized weights on the device once and then sends only configurations.

The sensitivity of a layer is its contribution to the action error. The server estimates it once for a model and a quantization method. It computes the configurations for a whole range of budgets from the saved sensitivities. A new budget then requires only the selection of the largest configuration within it. The policy releases memory before the functions of the next mission are loaded if the budget shrinks.

The optimizer and the runtime are designed for each other. The configuration of a new budget is not known when the runtime is built. The runtime therefore has to execute any mixture of bit-widths and switch between configurations within the memory. The allocation can in turn use only the bit-widths stored for the runtime. Separate copies for each bit-width would multiply the storage. The runtime instead derives most bit-widths from one 8-bit copy. The optimizer therefore computes the quantization error of these derived weights against the 8-bit model. This model then also replaces the original policy when the states of a task are collected.

\subsection{Optimizer}
\label{sec:optimizer}
The optimizer minimizes a first-order estimate of the accumulated error in Eq.~\eqref{eq:acc}. The allocation computes one common configuration for each budget. The reallocation is an option that refines this configuration for a single task. Algorithm~\ref{alg:alloc} summarizes the procedure.

\subsubsection{Sensitivity-Based Allocation}
\label{sec:sensitivity}
The optimizer uses the contributions of Eq.~\eqref{eq:contrib} as the sensitivity measure of the allocation. Evaluating every configuration is infeasible because their number grows exponentially with the number of layers. One backward pass of the original model for each of the six components of $\mathbf{E}$ gives the contributions of all layers at all bit-widths. The sensitivity $S_{l,b}$ of layer $l$ at $b$ bits is the median of $\lVert \mathbf{v}_{l,b} \rVert$ over frames of the demonstrations used for fine-tuning. The median limits the influence of a few states with very large gradients. Only the observations of these frames are used because the action error compares the outputs of two policies for the same observation. It can therefore also be computed on the states visited by the original policy. The common configuration $\mathbf{b}^{0}$ minimizes the sum of the squared sensitivities within the budget as in Eq.~\eqref{eq:dp}.
\begin{equation}
  \mathbf{b}^{0} = \arg\min_{M(\mathbf{b}) \le B} \sum_{l} S_{l,b_l}^2
  \label{eq:dp}
\end{equation}
The optimizer solves this problem exactly by dynamic programming over the memory. The sensitivities of the language layers and the action module are directly comparable because the errors of all layers have the same unit at the executed actions. The average bit-width of each module results from the allocation without a module-level rule. The objective treats the errors of different layers as independent to give the dynamic program one cost for every layer. The reallocation accounts for their interaction by the direction of the contributions.

We apply the established first-order approximation of an output change~\cite{qvla,acttune} to the accumulated error of the executed actions. It has been applied in the same vector form to the logits of image classifiers~\cite{dhiman2026compression}. Loss-based methods often use the second-order term~\cite{hawqv2} because the gradient of the loss is assumed to vanish at a trained model. However, the Jacobian of $\mathbf{E}$ does not vanish there because $\mathbf{E}$ is a vector. Only its magnitude has a minimum at the original weights.

\subsubsection{Reallocation with Task States}
\label{sec:region}
The common configuration serves every task and uses only the magnitude of the contributions. The same gradients also give the direction of every contribution and thus the cancellation between the errors of different layers at a given state. The optimizer can use this direction to refine the configuration for a task with available task states. This refinement is a safeguard for tight budgets because the errors of many layers at low precision add up there. The server collects the states $C$ of each task $k$ by running the original policy on it and requires no demonstrations. One run serves every budget because the original policy does not depend on the configuration.

The reallocation is restricted to the set $R$ of layers that generate the actions. A layer belongs to $R$ when its weights multiply the tokens of the actions and no token of the images or the instruction. The error of these layers enters the actions directly. The sum of their first-order contributions can therefore predict their effect on the accumulated error. The set $R$ is empty if the actions of a model are read from the tokens of a single backbone. Every task then uses the common configuration.

The reallocation starts from $\mathbf{b}^{0}$. The accumulated error $\mathbf{E}_0$ of the layers outside $R$ is measured once on each state in $C$ with only these layers quantized. The error of a configuration with other bit-widths in $R$ is predicted by adding the signed contributions of the layers in $R$. The reallocation for a task $k$ minimizes the mean magnitude of this error as in Eq.~\eqref{eq:predict}.
\begin{equation}
  \min_{M(\mathbf{b}_k) \le B} \; \operatorname*{mean}_{C} \Big\lVert \mathbf{E}_0 + \sum_{l \in R} \mathbf{v}_{l,b_{k,l}} \Big\rVert
  \label{eq:predict}
\end{equation}
This magnitude is small when the errors of the layers cancel. A similar search has refined an allocation for image classifiers~\cite{dhiman2026compression}. A move raises one layer in $R$ to the next bit-width within the budget and can lower another one at the same time. Its score is the mean change of this magnitude over $C$ plus the standard error of this mean. The standard error compensates for the bias of selecting the best of many candidates on a few states. Algorithm~\ref{alg:alloc} accepts the best move as long as its score is below zero.

Held-out states $H$ visited by the original policy from other initial states of the task decide on the acceptance of the refined configuration. The error of $\mathbf{b}^{0}$ is measured on these states with all layers quantized. The error of the refined configuration is predicted from it by the signed contributions and has to satisfy the same criterion as a single move. A task therefore keeps the common configuration if the gain is uncertain or no such states are available. The check decides for every model, task, and budget and leaves no choice to be made by hand. It requires no further closed-loop run and is completed before the deployment.

\begin{algorithm}[t]
\caption{Bit allocation of the proposed framework}
\label{alg:alloc}
\begin{algorithmic}[1]
\Require frames of the demonstrations, memory budgets
\Ensure $\mathbf{b}^{0}$ for every budget, optionally $\mathbf{b}_k$ for a task $k$
\State $S_{l,b} \gets$ median of $\lVert \mathbf{v}_{l,b} \rVert$ over the frames for all $l$ and $b$
\For{each budget $B$}
  \State $\mathbf{b}^{0} \gets$ solution of Eq.~\eqref{eq:dp} \Comment{common to all tasks}
  \If{task $k$ has states $C$ and $H$} \Comment{optional}
    \State $\mathbf{b}_k \gets \mathbf{b}^{0}$
    \While{the best move on $C$ scores below 0}
      \State $\mathbf{b}_k \gets$ configuration after this move
    \EndWhile
    \State keep $\mathbf{b}_k$ only if it scores below 0 on $H$
  \EndIf
\EndFor
\end{algorithmic}
\end{algorithm}

\subsection{Runtime}
\label{sec:runtime}
The configurations of the optimizer mix the bit-widths across the modules and change with the budget and the task. The runtime receives only the configuration and has to execute it without a change. The execution should keep the weights within the budget, reproduce the actions of the quantized policy, and keep the latency consistent across budgets. Fig.~\ref{fig:overview} shows that the runtime consists of a weight store that provides every layer at every bit-width, the resident weights of the current configuration, the mixed-precision kernels, and the configuration switch. We implement the runtime in C++ with CUDA kernels on top of our own on-device inference framework~\cite{oris_paper}. This work adds the weight store, the kernel formats for mixed precision, and the configuration switch.

\subsubsection{8-Bit Truncation}
\label{sec:trunc}
The most significant bits of an 8-bit code already form a code of fewer bits. One 8-bit copy of the model can therefore also provide the lower bit-widths as in MatGPTQ~\cite{matgptq}. The 8-bit codes of a group span the range from its smallest to its largest weight. The truncation to $b$ bits follows MatGPTQ by keeping the $b$ most significant bits of a code and taking the center of the values that share them. MatGPTQ optimizes its copy for the lower bit-widths because a plain truncation to 3 bits loses much of the accuracy~\cite{matgptq}. A plain truncation also reduces the magnitude of the weights. We restore this magnitude by multiplying the truncated weights of each matrix by the factor $\beta$ in Eq.~\eqref{eq:beta}.
\begin{equation}
  \beta = \frac{\sum w_8^2}{\sum w_8 w_b}
  \label{eq:beta}
\end{equation}
The 8-bit weights $w_8$ and the truncated weights $w_b$ are taken relative to the middle of the range of their group. The factor $\beta$ requires neither data nor training. It enters only the scales and the zero-points and leaves the shared codes unchanged. The 2-bit codes use smaller groups and are stored separately.

The weight store keeps one 8-bit copy, the 2-bit codes, and the scales of the other bit-widths. The CPU derives the codes of 3, 4, and 6 bits by a shift when a layer requires them. Only the truncated codes of the configuration are in memory while the weight store stays in storage. An 8-bit copy in memory would allow the same changes but release no memory.

\subsubsection{Mixed-Precision Kernels}
\label{sec:kernels}
The budget is met only if the device stores every layer at its assigned bit-width. However, an engine with kernels for only some of the bit-widths stores a layer in between at a higher one. TensorRT Edge-LLM supports 4- and 8-bit weights on Jetson Orin but no 2-, 3-, or 6-bit weights~\cite{edgellm}. The configurations of the lowest budget would need over 60\% more memory for their codes with these two alone. The proposed runtime stores the weights of each layer at its bit-width in groups with their own scales and zero-points. It unpacks them in the registers of the matrix multiplication as our inference framework~\cite{oris_paper} does for fixed formats. The weights exist in FP16 only in these registers. The remaining memory of the process is therefore almost independent of the configuration. The activations stay in FP16. They lie outside the budget for the weights and take little memory. Quantizing them might also lower the success rate without calibration~\cite{quantvla,vlaquantbench}.

The kernel is designed for the same latency of a layer at every bit-width instead of the shortest one. A multiplication with packed weights reads the codes, decodes them, and multiplies the decoded weights with the activations. Only the time for reading grows with the bit-width. A GPU reads the next codes during the current multiplication. The latency is therefore independent of the bit-width as long as the multiplication takes longer than the reading. Let $n$ denote the number of tokens that are multiplied with a weight after it is read. A device with a rate of $F$ multiplications per second and a memory bandwidth of $W$ bits per second satisfies this condition for weights of $b$ bits as in Eq.~\eqref{eq:tokens}.
\begin{equation}
  \frac{n}{F} \ge \frac{b}{W}
  \label{eq:tokens}
\end{equation}
The condition depends on the device only through $F$ and $W$ and on the kernel through $n$. The kernel increases $n$ by keeping a decoded weight in the registers for the multiplication with up to 128 tokens. The runtime selects the numbers of weights and tokens in a block of GPU threads by timing a few candidates once on the device.

The decoding should also take about the same time at every bit-width. The code layout limits the recovery of each code to two short steps. Codes of 2, 4, and 8 bits fill a 32-bit word evenly while some codes of 3 and 6 bits would lie across two words. We therefore store the latter in bit planes as MatGPTQ~\cite{matgptq} does for all bit-widths and choose the fewest planes with widths of powers of two. A 3-bit code consists of planes of 2 and 1 bits and a 6-bit code of planes of 4 and 2 bits. Each plane requires one shift and one logic operation.

\subsubsection{Configuration Switch}
A new budget or a new task requires a new configuration of the same model. A reload would open the model again and prepare its first inference. Algorithm~\ref{alg:switch} instead replaces only the layers with a different bit-width. The layers with a decreasing bit-width are replaced first. The weights therefore stay within the memory of the old configuration during this part and within that of the new configuration afterwards. The switch never exceeds the larger of the two. Some layers depend only on the denoising step and the runtime caches their outputs. It recomputes these outputs between the two parts of the switch because the memory use is the lowest then.

\begin{algorithm}[t]
\caption{Configuration switch}
\label{alg:switch}
\begin{algorithmic}[1]
\Require current configuration $\mathbf{b}$, new configuration $\mathbf{b}'$, weight store
\For{each layer $l$ with $b'_l < b_l$}
  \State free the weights of $l$ and place them at $b'_l$ bits
\EndFor
\State recompute the outputs fixed by the denoising step
\For{each layer $l$ with $b'_l > b_l$}
  \State free the weights of $l$ and place them at $b'_l$ bits
\EndFor
\end{algorithmic}
\end{algorithm}

\section{Experiments}
\label{sec:eval}
We evaluate the characterization and the allocation in simulation and the runtime on the device.

\subsection{Experimental Setup}
Table~\ref{tab:budgets} summarizes the models and the memory budgets.

\textit{Models and Benchmark:} We evaluate three VLA models that cover the common ways to generate continuous actions. The actions are decoded from the language model in one step by a regression head, generated by an action expert with attention to every language layer, or generated by a separate diffusion transformer from the language features. OpenVLA-OFT~\cite{openvlaoft} has a 32-layer language model and an action head that maps its hidden states to a chunk of 8 actions in parallel. \pio~\cite{pi05} consists of an 18-layer language model for the images and the instruction and an 18-layer action expert that generates a chunk of 50 actions by flow matching with 10 denoising steps. All 50 are executed as set in the released checkpoint. The LIBERO checkpoints of GR00T N1.7~\cite{gr00t} pass the features of the first 16 language layers of a vision-language model to a 32-layer diffusion transformer that generates the actions in 4 denoising steps. The delta commands of Eq.~\eqref{eq:acc} are the changes of the position and the rotation of the end effector in all three models. We use the published checkpoints without further training. They are fine-tuned on the suites Spatial, Object, Goal, and Long of LIBERO~\cite{libero} with 40 tasks in total. GR00T N1.7 has one checkpoint for each suite. The main evaluation uses LIBERO-Plus~\cite{liberoplus}. It perturbs these tasks by the camera, the light, the background, the layout, the initial pose of the robot, the instruction, and sensor noise. We draw four of its 10,030 variants at random for every task and each of these seven dimensions and obtain 1,120. None of these variants is used for training or calibration. We use them as the main evaluation because the calibration frames come from the demonstrations of LIBERO itself and the original policies already succeed there in at least 90\% of the episodes. A second set of 2,173 variants without overlap compares the framework at 3 bits per weight with the strongest prior allocation of each model in the main evaluation. The three models are also evaluated on 400 episodes of LIBERO from initial states 11 to 20 of every task.

\textit{Calibration Data:} The common configuration is computed on frames of the LIBERO demonstrations on which the models were fine-tuned. The four checkpoints of GR00T N1.7 share one common configuration. The reallocation collects its states on each task from ten initial states of LIBERO. Five are used to refine the configuration and the other five are held out to check the refinement. The set $R$ of Section~\ref{sec:region} holds the action expert and the projections of the actions and the timestep in \pio{}. It holds the self-attention layers of the diffusion transformer and the modules that encode and decode the actions and the timestep in GR00T N1.7. The action head of OpenVLA-OFT also reads a hidden state of the instruction. Its set $R$ is therefore empty. The evaluation starts from other initial states. No success rate enters the allocation. The results of the framework include the optional reallocation unless the common configuration is named.

\textit{Quantization and Budgets:} The weights of the quantized layers take 8, 6, 4, 3, or 2 bits. The activations remain in BF16 in the benchmark evaluation and in FP16 on the device. The main quantization method is the 8-bit truncation of Section~\ref{sec:trunc}. Its 8-bit copy stays within 0.5 points of the original policy on LIBERO-Plus. The second method is HQQ~\cite{hqq} on the original weights. We choose HQQ because it requires no calibration data. The allocation is then the only data-dependent part of the comparison. Both use groups of 128 weights, or of 64 weights at 2 bits. The vision encoder lies outside the configuration. It keeps its original weights in the benchmark evaluation and runs at 8 bits on the device. We evaluate the policy over a range of budgets instead of individual missions because the functions of a mission affect its memory only through the budget. The framework accepts any budget above the memory of all layers at 2 bits. Table~\ref{tab:budgets} sets six budgets per model by the average bit-width of the quantized layers from 2.5 to 5 bits to compare models of different sizes. The scales and the zero-points add 0.25 bits per weight and 0.5 at 2 bits for every method.

\begin{table}[t]
\caption{Models and Memory Budgets}
\label{tab:budgets}
\centering
\small
\begin{tabular}{@{}lrrr@{}}
\toprule
 & \pio{} & OpenVLA-OFT & GR00T N1.7 \\
\midrule
Quantized layers & 41 & 37 & 58 \\
Layers in $R$ & 23 & 0 & 21 \\
Execution horizon & 50 & 8 & 8 \\
Calibration frames & 1,536 & 1,600 & 1,600 \\
\midrule
\multicolumn{4}{@{}l}{Budget (MB) by bits per weight} \\
$\approx$ 2.5 & 720 & 2,076 & 659 \\
$\approx$ 3.0 & 864 & 2,491 & 790 \\
$\approx$ 3.5 & 1,007 & 2,907 & 944 \\
$\approx$ 4.0 & 1,151 & 3,322 & 1,054 \\
$\approx$ 4.5 & 1,295 & 3,737 & 1,180 \\
$\approx$ 5.0 & 1,439 & 4,152 & 1,318 \\
\bottomrule
\end{tabular}
\end{table}

\textit{Baselines:} We compare the allocation of the proposed framework with uniform precision and with the methods of Section~\ref{sec:related} for the problem of Section~\ref{sec:problem}. These methods select the bit-width of each layer under a given budget without closed-loop runs of the quantized policy. The other methods in Table~\ref{tab:prior} fix the budget or the share of the layers in advance or require the closed loop. QVLA assigns the bits of single channels and has a lower success rate than ActQuant at every budget below 4 bits~\cite{actquant}. Mix-QVLA requires the probabilities of discrete action tokens. \pio{} and GR00T N1.7 do not output them. The remaining methods differ in their sensitivity score. We therefore select one method for each type of score. HIGGS~\cite{higgs} represents the scores that do not involve actions, such as those of HAWQ-V2, Dhiman, GAMMA, and DepthQuant. It also solves the same allocation problem as our framework. ActQuant~\cite{actquant} represents the dependence between the activations and the actions. SACQ~\cite{sacq} represents the methods based on the action error, such as AGQ and ActTune.

The comparison covers only the allocation of each method. ActQuant and SACQ allocate the bits before the tuning of the weights and HIGGS allocates them separately from its vector grids. The allocation can therefore be taken out of each method with its own score and rule. The quantization method, the memory accounting, and the unit of the allocation are the same for all methods. This unit is a layer instead of the single matrices of the original methods. We call the results SACQ-, ActQuant-, and HIGGS-style allocations because they include neither the tuned parameters nor the vector codes of these methods. The figures and tables shorten them to the names of the methods. The budget covers the language model and the action modules because the robot has to store all of their layers. The original methods count their budgets over other sets of layers. We keep their definitions and complete them for every model and budget. Table~\ref{tab:adapt} lists the resulting bit-widths of the action module and its input and output projections.

HIGGS was designed for language models. The layers after the language model do not affect its output and have a score of zero. The formula therefore assigns 2 bits to them. We also evaluate a version with 8-bit action I/O. It protects the input and output projections of the actions and raises the action expert of \pio{} to 8 bits once the language layers keep 3 bits on average. ActQuant protects the action module with 16 bits. Only OpenVLA-OFT has room for this at every budget. The score of ActQuant therefore also allocates the bits of the action module in the other two models. SACQ balances the average bit-widths of the language model and the action module in GR00T N1.7 but leaves the action head and the proprioception projector of OpenVLA-OFT unquantized. We keep both rules and also balance \pio{} because its action expert is a transformer. ActQuant and SACQ assign 4 bits to the remaining layers of GR00T N1.7 as in~\cite{sacq}. We do the same in \pio{}.

\begin{table}[t]
\caption{Bit-Widths of the Action Layers in Each Allocation}
\label{tab:adapt}
\centering
\small
\setlength{\tabcolsep}{6pt}
\begin{tabular}{@{}llccc@{}}
\toprule
 & & \multicolumn{2}{c}{\pio{}, GR00T N1.7} & OpenVLA-OFT \\
\cmidrule(lr){3-4} \cmidrule(l){5-5}
Allocation & Score & Module & I/O & Module \\
\midrule
HIGGS & Perplexity & 2 & 2 & 2 \\
HIGGS, 8-bit action I/O & Perplexity & 2 or 8 & 8 & 8 \\
ActQuant & Dependence & By score & 4 & 16 \\
SACQ & Action error & Balanced & 4 & 16 \\
\midrule
Ours & Action error & By score & By score & By score \\
\bottomrule
\end{tabular}
\end{table}

Uniform precision assigns one bit-width to all quantized layers. A second version raises the layers outside the language model to 8 bits in \pio{}, 16 bits in OpenVLA-OFT, and 4 bits in GR00T N1.7. The diffusion transformer of GR00T N1.7 shares the bit-width of the language layers. We report the largest of these configurations within each budget.

\textit{Metric:} We report the success rate over the variants or episodes. Every configuration and the original policy run each variant and episode once. The simulator restores the same initial state and uses the same random seed for all of them. The bit-widths are therefore the only source of a difference between two success rates. A repeated run gave the same outcome in over 99\% of the episodes. Uniform HQQ at 3 bits in the setting of~\cite{sacq} reaches 81.8\% on LIBERO with GR00T N1.7 against 79.7\% reported there. The results use the 8-bit truncation unless HQQ is named. The evaluation runs on NVIDIA RTX Ada Generation GPUs.

\subsection{Validation of the Characterization}
\label{sec:errsr}
The most sensitive layers of Section~\ref{sec:charac} determine much of the success rate. Uniform HQQ at 3 bits reaches 27.8\% in GR00T N1.7. The success rate increases to 69.6\% when the third language layer and the action encoder are raised to 6 bits and six layers of the diffusion transformer are lowered to keep the memory constant. The same exchange with the fourth language layer instead of the third reaches only 30.9\% although both layers have the same size and function. The residual stream does not dilute the error of the third layer because the massive activations carry this error. Restoring its output at the one or two tokens with these activations removes more than 85\% of the action error at 2 bits while restoring as many random tokens removes almost none. The second language layer of OpenVLA-OFT shows the same behavior. A single weight of this layer has been reported as critical in its language model Llama-2-7B~\cite{yu2024superweight}. The function and the size of a layer thus do not reveal its sensitivity.

Insufficient precision causes different failures in different modules. The language layers refine the representation of the scene and the instruction while the layers of the action module refine or output the action. We quantize one part to 2 bits and keep every other layer at 8 bits to separate these failures. Table~\ref{tab:failure} lists the success rate and compares the commands of an inference with those of the 8-bit model on held-out states. The correlation over the states measures the response of the policy to the scene and the instruction. The shift is the distance between the mean commands of the two models divided by the root mean square length of the commands of the 8-bit model. It measures an error common to all states. The last column gives the difference in memory between 2 and 8 bits.

\begin{table}[t]
\caption{Success Rate (\%) and Commands with One Part at 2 Bits}
\label{tab:failure}
\centering
\small
\setlength{\tabcolsep}{6pt}
\begin{tabular}{@{}llrrrr@{}}
\toprule
Model & Part at 2 bits & Rate & Corr. & Shift & MB \\
\midrule
\pio{} & None & 68.8 & & & \\
 & Language model & 34.0 & 0.95 & 0.02 & 1,405 \\
 & Action expert & 59.0 & 1.00 & 0.04 & 319 \\
\midrule
OpenVLA-OFT & None & 70.4 & & & \\
 & Language model & 8.3 & 0.88 & 0.13 & 4,857 \\
 & Output layer & 1.3 & 0.99 & 0.65 & 0.02 \\
\midrule
GR00T N1.7 & None & 75.3 & & & \\
 & Language layers & 0.0 & 0.20 & 0.22 & 604 \\
 & Diffusion transformer & 74.2 & 0.99 & 0.02 & 811 \\
 & Action enc. and dec. & 71.6 & 0.99 & 0.02 & 6 \\
\bottomrule
\end{tabular}
\end{table}

Low precision in the language layers shrinks the motion. The diffusion transformer of GR00T N1.7 receives the scene only through the features of these layers. Its commands shrink to 8\% of their magnitude with the language layers at 2 bits and hardly correlate with those of the 8-bit model. No variant succeeds. The rankings of 33 configurations of this model by this correlation and by the success rate have a Spearman coefficient of 0.97. The commands of OpenVLA-OFT with its language model at 2 bits remain correlated with those of the 8-bit model but shrink to 62\%. The success rate falls to 8.3\%. The commands of \pio{} shrink only to 82\% with a smaller loss in success rate. A possible reason is the attention of its action expert to all language layers instead of a single feature.

Low precision in an output layer can instead shift the motion. The commands of OpenVLA-OFT with its output layer at 2 bits remain correlated with those of the 8-bit model. However, all commands are offset by nearly the same amount. No later layer can correct this error. The same layer has been found critical at 3 bits~\cite{vlaquantbench} and at 2 bits~\cite{khatri2026where}.

The memory of a module does not indicate its effect on the success rate. Raising the output layer of OpenVLA-OFT to 8 bits requires 0.02~MB and recovers 69.1 points. The action encoder and decoder of GR00T N1.7 recover 3.7 points for 6~MB and the diffusion transformer recovers 1.1 points for 811~MB. The action expert of \pio{} has the same function as this transformer but recovers 9.8 points for 319~MB. A module-level rule ignores these differences.

\begin{figure}[t]
\centering
\includegraphics[width=\textwidth,alt={Three scatter plots, one for each model, of the success rate over the action error of quantized policies, each with an isotonic regression curve that falls as the error grows.}]{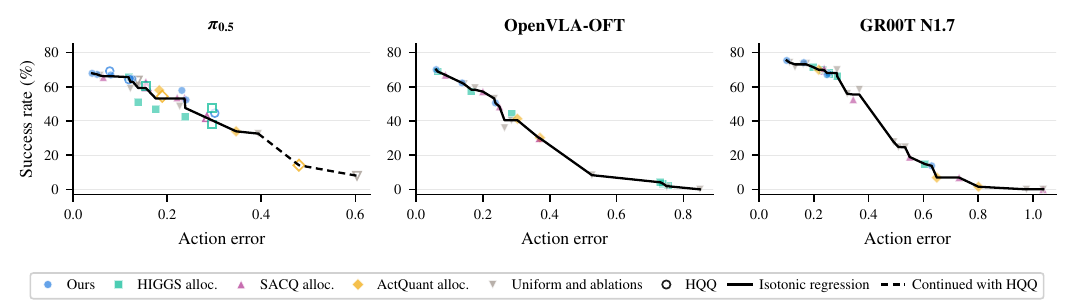}
\caption{Success rate versus action error of the quantized policies.}
\label{fig:proxy}
\end{figure}

The measured action error tracks the success rate of the quantized policies within each model. We measure it on held-out states for 80 configurations with the truncation. The isotonic regression in Fig.~\ref{fig:proxy} describes the decrease of the success rate with this error in every model. The success rate of a configuration lies on average within 4.4 points of the regression through the others. However, configurations with nearly equal errors differ by up to 15 points in \pio{}. The regression of \pio{} also fits the HQQ configurations in its range to 2.7 points on average.

The sharp drops in the success rate follow the same curve. The success rate of GR00T N1.7 stays above 65\% up to an error of 0.29 and falls below 30\% from 0.49 on. Every allocation drops where its error crosses this range. The corresponding budget is smaller for the framework than for uniform precision and the SACQ- and ActQuant-style allocations. The success rate of the framework falls to 13.8\% at an additional budget of 590~MB below those of Table~\ref{tab:budgets}. A single layer such as the output layer of OpenVLA-OFT or many layers such as the language layers of GR00T N1.7 can cause the drop. The action error captures both.

The first-order estimates rank single layers reliably but whole configurations less so. Their rank correlation with the measured errors in GR00T N1.7 is 0.97 for single transformer layers and 0.65 for whole configurations. They underestimate the error of the language layers. The measured error with all language layers at 2 bits is at least 2.8 times the estimate in every model. Each language layer of GR00T N1.7 slightly shortens the motion at 2 bits. These losses accumulate over the layers but are missing in the first-order term. We therefore use the estimates for the allocation and the measured error for the comparison of configurations.

\subsection{Benchmark Evaluation}
\label{sec:evaluation}

\begin{figure}[t]
\centering
\includegraphics[width=\textwidth,alt={Six line charts of the success rate on LIBERO-Plus over the memory budget for three models, with the 8-bit truncation in the upper row and HQQ in the lower row. The lines are the proposed framework, uniform precision, HIGGS, HIGGS with 8-bit action I/O, SACQ, ActQuant, and the original policy.}]{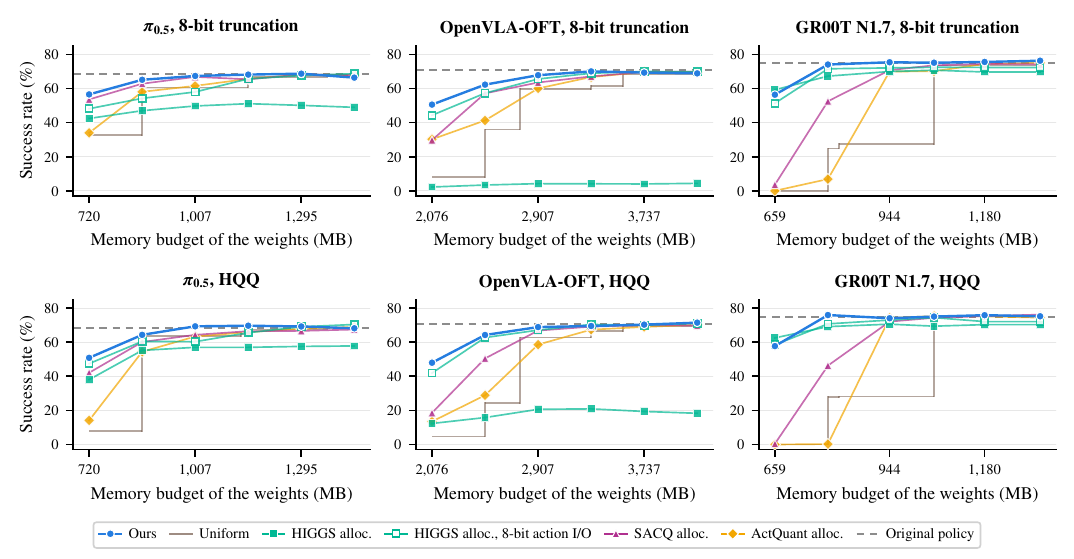}
\caption{Success rate on LIBERO-Plus versus memory budget.}
\label{fig:budget}
\end{figure}

\subsubsection{Comparison with Uniform Precision}
The proposed framework achieves a higher success rate than uniform precision in all three models at the memory of uniform 3 and 4 bits in Fig.~\ref{fig:budget}. The difference is the largest in GR00T N1.7 at 3 bits with 24.7\% for uniform precision and 74\% for the framework. The diffusion transformer of this model holds half of the weights but contributes little to the action error. Uniform precision assigns the same bit-width to this module and to the language layers while the framework assigns 2.3 and 3.9 bits on average. The framework is within 1 point of the original policy at 4 bits in every model.

Uniform precision leaves memory unused at a budget between two bit-widths. The framework also uses this memory. Only uniform 2 bits fits the lowest budget and loses more than half of the success rate while the framework keeps most of it in every model.

\subsubsection{Comparison with Prior Allocations}
\label{sec:prior_alloc}
\begin{figure}[t]
\centering
\includegraphics[width=\textwidth,alt={Three maps of colored cells, one for each model, with one column for each layer and one row for each allocation at about 3 bits per weight. A darker blue means more bits, from 2 to 16. The rows are the proposed framework, SACQ, ActQuant, and HIGGS with 8-bit action I/O. The framework gives most bits to a few single layers, such as the output layer of the head in OpenVLA-OFT and the third language layer in GR00T N1.7, and leaves most of the diffusion transformer of GR00T N1.7 at 2 bits.}]{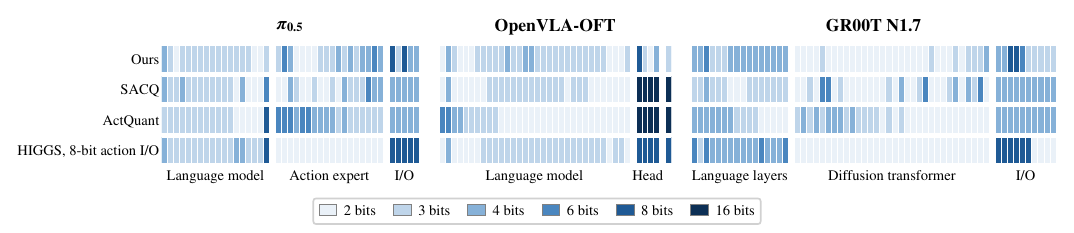}
\caption{Bit-widths of the layers at about 3 bits per weight.}
\label{fig:bitmap}
\end{figure}
The proposed framework is effective in all three models without any change. It loses 4.3 percentage points of the original success rate at 3 bits per weight on average over the three models versus more than 10 points for every prior allocation. Its mean success rate is on par with the best prior allocation at 5 bits and 6.5 points higher at 2.5 bits. The success rate thus falls later and less on average because the framework reserves memory for the layers that cause the sharp drops of Section~\ref{sec:errsr}. Every prior allocation falls more than 10 points behind the best one in at least one model. The SACQ- and ActQuant-style allocations drop below 4\% at the lowest budget of GR00T N1.7 while the framework reaches 56.3\%. Most allocations reach the success rate of the original policy at the largest budgets but none requires less memory than the framework for a success rate within 3 points of it. GR00T N1.7 requires 790~MB with the framework and 1,054~MB with uniform precision. The framework remains at least 2.1 points ahead of the strongest prior allocation of each model on the second set of variants. Each prior allocation in Fig.~\ref{fig:bitmap} falls behind in at least one model because it assigns too many bits to the action module, too few, or a suitable number to the wrong layers.

\textit{Too many bits for the action module:} SACQ always lowers a layer in the module with the higher average bit-width and thus keeps both modules at about the same precision. The SACQ-style allocation stays within 3 points of the framework in \pio{} because this balance changes little there. However, the diffusion transformer of GR00T N1.7 tolerates 2 bits. The additional bits of this module are missing in the sensitive language layers. The SACQ-style allocation reaches 52.5\% at 3 bits per weight versus 74\% for the framework. An unquantized action head as in SACQ and ActQuant reserves memory for the whole head of OpenVLA-OFT although only its output layer is sensitive. The search of QbD-VLA leads to the same finding~\cite{qbdvla}. The framework assigns 8 bits to this layer at almost no memory and at most 4 bits to the rest of the head at a tight budget. This allocation releases 230~MB for the language layers. The framework reaches 50.5\% at the lowest budget versus about 30\% with an unquantized head.

\textit{Too few bits for the action module:} The HIGGS-style allocation scores only the language model and leaves all later layers at 2 bits at every budget. A higher precision of the language layers cannot compensate for the error of these layers in \pio{} and OpenVLA-OFT. The HIGGS-style allocation stays below 52\% in \pio{} and below 5\% in OpenVLA-OFT. The version with 8-bit action I/O recovers in OpenVLA-OFT but falls up to 10.9 points behind the framework in \pio{} because the action expert remains at 2 bits until the budget allows 8 bits for it. GR00T N1.7 tolerates such an allocation. The HIGGS-style allocation exceeds the framework at the lowest budget of this model on LIBERO-Plus by 2.9 points with the truncation and by 4.8 points with HQQ because it assigns every remaining bit to the language layers. It saturates at about 70\% with the other layers at 2 bits.

\textit{The wrong layers:} The ActQuant-style allocation comes close to the derived bit-width difference in \pio{}. However, it assigns many bits to early layers of the action expert with little contribution to the action error and leaves 14 of the 18 language layers at 2 bits at the lowest budget. The success rate falls to 33.9\% versus 56.5\% for the framework. A suitable average bit-width is thus not sufficient unless the bits reach the sensitive layers.

\begin{table}[t]
\caption{Bit-Width Difference of the Action Module and Success Rate (\%) at About 3 Bits per Weight}
\label{tab:split}
\centering
\small
\setlength{\tabcolsep}{6pt}
\begin{tabular}{@{}lrrrrrr@{}}
\toprule
 & \multicolumn{2}{c}{\pio{}} & \multicolumn{2}{c}{OpenVLA-OFT} & \multicolumn{2}{c}{GR00T N1.7} \\
\cmidrule(lr){2-3} \cmidrule(lr){4-5} \cmidrule(l){6-7}
Allocation & Bits & Rate & Bits & Rate & Bits & Rate \\
\midrule
Derived & $+1.1$ & & $+2.5$ & & $-2.2$ & \\
\midrule
Ours & $+0.6$ & 65.1 & $+0.8$ & 62.2 & $-1.7$ & 74.0 \\
Ours, common only & $+0.6$ & 64.6 & $+0.8$ & 62.2 & $-1.7$ & 74.1 \\
SACQ & $+0.1$ & 62.8 & $+13.4$ & 57.1 & $0.0$ & 52.5 \\
HIGGS & $-1.2$ & 47.0 & $-0.9$ & 3.4 & $-2.5$ & 67.2 \\
HIGGS, 8-bit action I/O & $-1.2$ & 54.2 & $+5.2$ & 57.2 & $-2.4$ & 71.5 \\
ActQuant & $+1.5$ & 58.0 & $+13.4$ & 41.3 & $-0.4$ & 6.9 \\
\midrule
Training loss & $+0.6$ & 65.1 & $+0.7$ & 63.1 & $-2.0$ & 73.9 \\
Relative weight error & $+1.2$ & 64.3 & $+0.3$ & 59.3 & $0.0$ & 24.6 \\
Absolute weight error & $-0.1$ & 59.6 & $-0.9$ & 40.3 & $-1.5$ & 69.9 \\
\bottomrule
\end{tabular}
\end{table}

The first two failures follow from the bit-width difference derived in Section~\ref{sec:charac}. Table~\ref{tab:split} compares it with the difference of each allocation at about 3 bits per weight. The last three rows replace the action error by the training loss or by the error of the weights. The derived difference is positive in \pio{} and negative in GR00T N1.7. A rule suited to one of these models therefore does not suit the other. However, the runs in OpenVLA-OFT confirm only the sensitivity of the output layer. The SACQ-style allocation without its rule assigns no more bits to the head than to the language layers and still reaches 63.3\%. The framework stays within 1.7 bits of the derived difference in every model because it minimizes the same error. Each prior allocation and each score based on the weight error deviates by over 2 bits in at least one model.

\begin{figure}[t]
\centering
\includegraphics[width=\textwidth,alt={Three line charts of the success rate on LIBERO over the memory budget, one for each model, with the same lines as the figure for LIBERO-Plus.}]{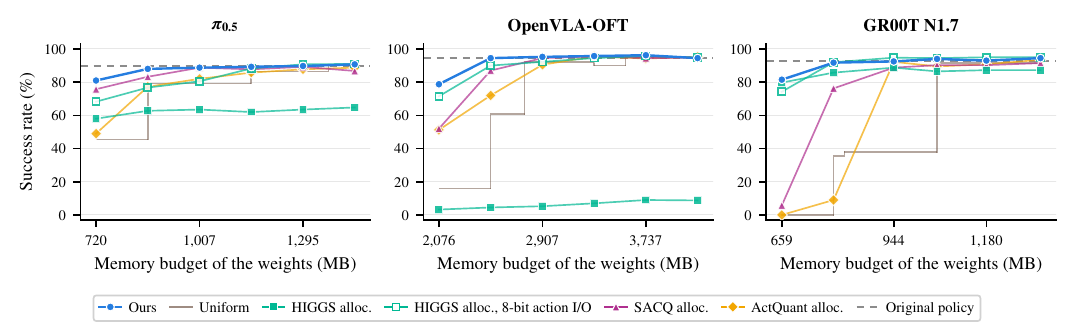}
\caption{Success rate on LIBERO versus memory budget.}
\label{fig:libero}
\end{figure}

Fig.~\ref{fig:libero} shows the same result on LIBERO. The proposed framework is the only allocation within 3 points of the original policy in all three models at all but the lowest budget. It is on par with the HIGGS-style allocation at the lowest budget of GR00T N1.7 with 81.5\% while the SACQ- and ActQuant-style allocations fall below 6\%. It exceeds the best of the other allocations by more than 5 points at the lowest budget of the other two models. One sensitivity measure is thus sufficient for all three models without a separate rule.

\subsection{Ablation and Sensitivity Studies}
\label{sec:ablation}

\subsubsection{Effect of Score and Rule}
\label{sec:rule}
The framework combines a sensitivity measured at the executed actions with an allocation without a module-level rule. We replace them one at a time and then examine the accumulation over the steps.

The first experiment replaces the action error by the quantization error of the weights. Table~\ref{tab:split} shows that neither the relative nor the absolute error suits all three models. The relative error is about the same in every layer at a given bit-width. The allocation therefore raises small layers first regardless of their effect on the actions. This suits \pio{} because a layer of its action expert holds less than a quarter of the weights of a language layer. The same score assigns 3 bits to nearly every layer of GR00T N1.7 at the memory of uniform 3 bits and reaches only 24.6\%. The absolute error follows the magnitude of the weights instead. It leaves the second language layer of OpenVLA-OFT at 2 bits although this layer contributes the most to the action error among the language layers. The success rate is 40.3\%. The training loss is computed at the output of the policy like the action error and leads to success rates within 1 point of it in every model. However, it requires recorded actions and provides no direction for the reallocation.

\begin{table}[t]
\caption{Success Rate (\%) with and without Module-Level Rules}
\label{tab:rule}
\centering
\small
\setlength{\tabcolsep}{6pt}
\begin{tabular}{@{}lllrrr@{}}
\toprule
Scores & Model & Rule & MB & With & Without \\
\midrule
Ours & \pio{} & Equal average bits & 864 & 63.8 & 64.6 \\
 & OpenVLA-OFT & Equal average bits & 2,076 & 53.1 & 50.5 \\
 & GR00T N1.7 & Equal average bits & 790 & 55.9 & 74.1 \\
\midrule
SACQ & \pio{} & Equal average bits & 720 & 53.6 & 54.6 \\
 & & & 864 & 62.8 & 62.0 \\
 & OpenVLA-OFT & 16-bit action head & 2,076 & 29.7 & 48.0 \\
 & & & 2,491 & 57.1 & 63.3 \\
 & GR00T N1.7 & Equal average bits & 659 & 3.6 & 31.8 \\
 & & & 790 & 52.5 & 70.4 \\
 & & Also 4 bits elsewhere & 659 & 3.6 & 59.6 \\
 & & & 790 & 52.5 & 74.4 \\
\midrule
ActQuant & \pio{} & 16-bit action module & 1,439 & 52.1 & 67.9 \\
 & OpenVLA-OFT & 16-bit action head & 2,491 & 41.3 & 59.9 \\
\bottomrule
\end{tabular}
\end{table}

The second experiment adds a module-level rule to an allocation or removes it with the same scoring procedure. Table~\ref{tab:rule} lists the success rates with the common configuration of the framework. The rule fixes the share of the action module before the comparison of the sensitivities and takes the reserved bits from the language layers. Equal average bit-widths change the success rate of the framework by $-0.8$ points in \pio{}, $+2.6$ in OpenVLA-OFT, and $-18.2$ in GR00T N1.7. The diffusion transformer of GR00T N1.7 gains little from the added bits because its residual updates are small. The cost of a rule also increases at a tighter budget. The 16-bit head lowers the success rate of the SACQ-style allocation in OpenVLA-OFT by 6.2 points at 2,491~MB and by 18.3 points at 2,076~MB. SACQ also uses the action error as its score. The SACQ-style allocation without its rules distributes the budget by the same principle as the framework and stays within 4 points of it on either side in every model at both budgets. The gain over the SACQ-style allocation therefore comes from the allocation across the modules instead of a better score. The two rules together lower the success rate by 56 points at the lowest budget of GR00T N1.7. The equal average bit-widths and the fixed 4 bits of the other layers each cause about half of this loss. The effect of a module-level rule thus depends on the model and the budget and can far exceed that of the choice among sensitivity scores at the policy output.

The accumulated error leads to nearly the same allocation as the error of the single steps because the error grows at a similar rate in most layers. Scoring each layer by the single steps with HQQ changes at most 10 layers of a model. The success rate at the lowest budget is unchanged in \pio{} and falls by 2.3 points in OpenVLA-OFT. The accumulation instead matters for the reallocation. The position error accumulated over eight steps is at least 0.73 times the sum of the lengths of the single-step errors with HQQ at an average of 2 to 4 bits versus 0.35 for errors in independent directions. The errors of the steps thus mostly keep their direction. The reallocation uses the direction of the accumulated error to cancel the errors of different layers.

\subsubsection{Effect of Task States}
\label{sec:realloc}
The refinement with task states matters only at a tight budget. It changes the success rate on LIBERO-Plus by less than one point in every evaluated case except the lowest budget of \pio{}. The common configuration is sufficient in all other cases and requires no task states.

The reallocation is effective at the lowest budget of \pio{} because the common configuration shortens the motion there. The end effector covers about 95\% of the distance of the 8-bit model in the first chunk. This error has the same direction at every state. The signed contributions can therefore cancel a part of it. The reallocation restores about a third of the missing distance with both quantization methods while the rest of the error stays the same. The success rate rises by 4.2 points with the truncation and by 6.2 points with HQQ. The same procedure without the signs restores no distance and gains about 1 point. The gain thus comes from the signs and also holds with demonstration frames.

The other cases leave little potential for the reallocation. The end effector already covers about 99\% of the distance at the next budget of \pio{}. Two thirds of the layers in $R$ have 2 bits in GR00T N1.7.

\subsubsection{Sensitivity to Quantization Method}
\label{sec:hqq}
The comparison with HQQ tests these results on a second quantization method. HQQ optimizes the zero-points of every bit-width separately while the truncation derives them from one copy. The rankings of the layers by the two methods at 2 bits have a rank correlation of at least 0.89 in every model.

The comparison with the prior allocations in the lower row of Fig.~\ref{fig:budget} leads to the same result. The SACQ- and ActQuant-style allocations fall below 19\% at the lowest budget of OpenVLA-OFT while the framework reaches 47.9\%. The HIGGS-style allocation with 8-bit action I/O comes close in this model but falls up to 9 points behind in \pio{}. The same failures occur in GR00T N1.7 at 3 bits per weight. The SACQ-style allocation reaches 46.3\% and the ActQuant-style allocation less than 1\% while the framework stays at the level of the original policy.

Smaller quantization groups do not close the gap between uniform precision and the framework. Uniform HQQ at 3 bits with groups of 64 weights requires more memory than the framework with groups of 128 but stays 14.8 points below it on LIBERO in GR00T N1.7.

\subsubsection{Sensitivity to Execution Horizon}
\label{sec:steps}
\begin{table}[t]
\caption{Success Rate (\%) of \pio{} with Two Execution Horizons}
\label{tab:steps}
\centering
\small
\begin{tabular}{@{}lrr@{}}
\toprule
Allocation & 50 steps & 8 steps \\
\midrule
8-bit model & 68.8 & 84.2 \\
Ours & 65.1 & 84.0 \\
SACQ & 62.8 & 83.4 \\
HIGGS, 8-bit action I/O & 54.2 & 79.9 \\
\bottomrule
\end{tabular}
\end{table}
A policy with a long execution horizon can compensate for low precision by more frequent observations. The loss of \pio{} at 3 bits per weight against the 8-bit model in Table~\ref{tab:steps} nearly disappears for the framework and the SACQ-style allocation when the horizon is reduced from 50 to 8 steps. The accuracy of the actions does not change. The policy instead corrects the accumulated error by observing the object again before grasping it. Such a policy can thus trade computation time for memory. The other two models already use a horizon of 8 steps.

\subsection{Deployment Evaluation}
\label{sec:deployment}
We evaluate the runtime of Section~\ref{sec:runtime} on a Jetson AGX Orin with the configurations of the 8-bit truncation. The board has 64~GB of memory and runs in the MAXN mode.

\subsubsection{Runtime Cost}

\begin{table}[t]
\caption{Performance of the Proposed Framework on Jetson AGX Orin}
\label{tab:engine}
\centering
\small
\setlength{\tabcolsep}{6pt}
\begin{tabular}{@{}lrrrrrr@{}}
\toprule
Model & Budget & Weights & Peak & Latency & Energy & Cosine \\
 & (MB) & (MB) & (MB) & (ms) & (J) & similarity$^{\mathrm{a}}$ \\
\midrule
\pio{} & 720 & 716 & 1,773 & 167 & 8.8 & 0.99997 \\
 & 864 & 860 & 1,866 & 172 & 9.0 & 0.99998 \\
 & 1,007 & 1,003 & 2,002 & 172 & 9.1 & 0.99998 \\
 & 1,151 & 1,147 & 2,127 & 171 & 9.3 & 0.99998 \\
 & 1,295 & 1,290 & 2,269 & 172 & 9.4 & 0.99998 \\
 & 1,439 & 1,433 & 2,391 & 173 & 9.5 & 0.99998 \\
 & 8-bit model & 2,303 & 3,201 & 181 & 10.0 & 0.99998 \\
\midrule
OpenVLA-OFT & 2,076 & 2,023 & 3,675 & 360 & 21.9 & 0.99997 \\
 & 2,491 & 2,428 & 4,000 & 366 & 22.6 & 0.99997 \\
 & 2,907 & 2,833 & 4,380 & 363 & 22.7 & 0.99998 \\
 & 3,322 & 3,237 & 4,769 & 359 & 22.7 & 0.99998 \\
 & 3,737 & 3,642 & 5,171 & 361 & 23.0 & 0.99998 \\
 & 4,152 & 4,047 & 5,592 & 367 & 23.6 & 0.99998 \\
 & 8-bit model & 6,644 & 8,156 & 374 & 24.9 & 0.99998 \\
\midrule
GR00T N1.7 & 659 & 659 & 1,423 & 68 & 3.3 & 0.99997 \\
 & 790 & 790 & 1,536 & 69 & 3.4 & 0.99996 \\
 & 944 & 943 & 1,677 & 70 & 3.4 & 0.99997 \\
 & 1,054 & 1,054 & 1,782 & 71 & 3.5 & 0.99997 \\
 & 1,180 & 1,179 & 1,887 & 72 & 3.5 & 0.99997 \\
 & 1,318 & 1,316 & 2,014 & 73 & 3.6 & 0.99997 \\
 & 8-bit model & 2,108 & 2,717 & 79 & 3.9 & 0.99997 \\
\bottomrule
\multicolumn{7}{@{}p{0.72\textwidth}@{}}{\footnotesize Peak: memory of the process including the GPU but without the reclaimable pages of mapped files such as the token embeddings. $^{\mathrm{a}}$Median similarity of the output actions to PyTorch fake quantization at the same bit-widths.}
\end{tabular}
\end{table}
Table~\ref{tab:engine} gives the memory, the latency, and the energy of one inference at each budget. The preprocessing of the images is excluded. The energy is the product of the duration and the mean board power including idle power.

\textit{Memory:} The weights stay within the budget and the peak memory follows it. The memory beyond the weights changes by less than 0.2~GB over the budgets because the runtime does not expand the weights in memory. A reservation of 1.1~GB covers it for \pio{} at every budget. Increasing the memory assigned to the policy from 2 to 2.5~GB in the next mission raises the success rate of \pio{} by 3.6 points. The storage holds all five bit-widths and takes about 1.4 times one 8-bit copy with the truncation and about three times with HQQ.

\textit{Latency and Energy:} The latency varies by at most 7.4\% in every model while the budget doubles. The latency and the energy stay below those of the 8-bit model. The FP16 multiplication rate and the memory bandwidth of this device require about 110 tokens at 8 bits and about 30 at 2 bits in Eq.~\eqref{eq:tokens}. The language models of \pio{} and OpenVLA-OFT process more than 500 tokens. The diffusion transformer of GR00T N1.7 processes only 41 and causes most of the variation in this model. The 15~W mode of the board reduces the multiplication rate by a factor of 8.5 but the bandwidth only by 1.5. It thus requires fewer than 20 tokens at 8 bits. The variation in GR00T N1.7 falls to 3.6\% in this mode as Eq.~\eqref{eq:tokens} predicts while that in the other two models stays below 4\% in both modes.

\begin{figure}[t]
\centering
\includegraphics[width=\textwidth,alt={Six line charts over the bit-width of the language model for three models. The upper row shows the peak memory and the lower row the latency of our runtime, vla.cpp, and TensorRT Edge-LLM.}]{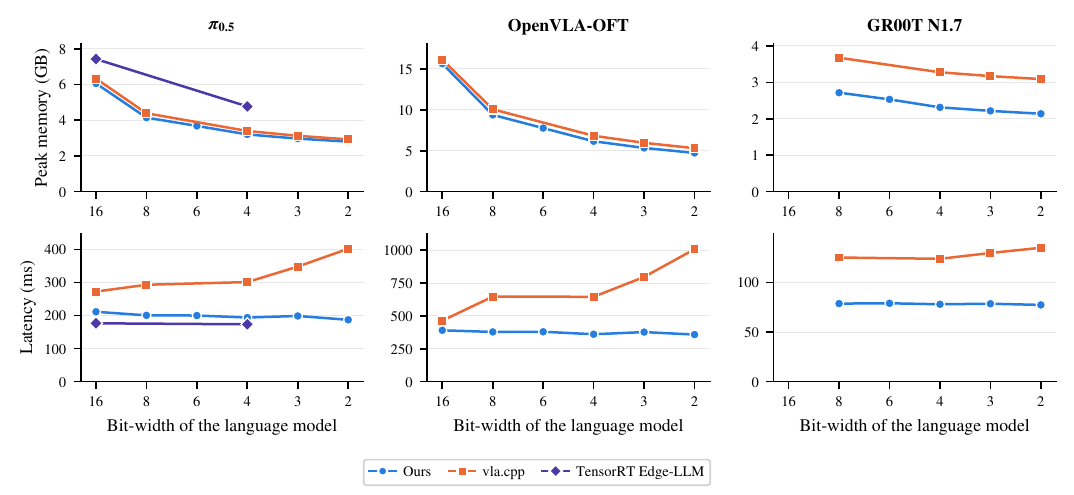}
\caption{Peak memory and latency versus bit-width of the language model.}
\label{fig:engines}
\end{figure}

\textit{Comparison with Other Engines:} The effect of the bit-width on the latency differs between the engines. Fig.~\ref{fig:engines} varies only the bit-width of the language model in our runtime, vla.cpp~\cite{vlacpp}, and TensorRT Edge-LLM~\cite{edgellm}. The other layers stay at 8 bits in GR00T N1.7 and at 16 bits in the other two models. Every engine reproduces the actions of PyTorch with the same weights of \pio{}. The latency of vla.cpp in our runs on this board is higher at 8 and 4 bits than at 16 bits and increases further below 4 bits because its low-bit kernels quantize the activations before every multiplication and rescale the result for small groups of weights. It more than doubles from 16 to 2 bits in OpenVLA-OFT because the language model accounts for nearly all of the latency. The latency of our runtime does not increase down to 2 bits in any model. TensorRT Edge-LLM is 11\% faster for \pio{} at 4 bits but requires more memory and supports no lower bit-width on this board. It also requires another engine for a new budget because the bit-widths are fixed when the engine is built. Every engine is faster with 8-bit activations, but their error lies outside the sensitivity measure.

\begin{figure}[t]
\centering
\includegraphics[width=0.56\textwidth,alt={Horizontal bars of the time until the next action after a budget change for three models, comparing the replacement of layers with a reload.}]{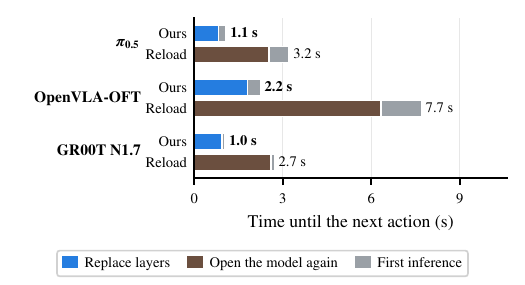}
\caption{Time until the next action after a budget change.}
\label{fig:switch}
\end{figure}

\begin{figure}[t]
\centering
\includegraphics[width=0.56\textwidth,alt={Weight memory and latency over time for three models while the budget falls step by step and rises again. The memory follows the budget and the latency stays nearly the same.}]{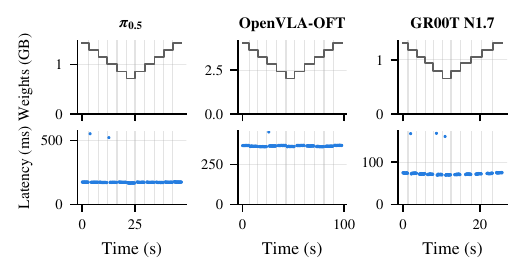}
\caption{Weight memory and latency under a changing budget.}
\label{fig:trace}
\end{figure}

\subsubsection{Pipeline Validation}

\textit{Action Agreement:} The runtime uses the same quantized weights as the benchmark evaluation but different kernels and an 8-bit vision encoder. We therefore compare its actions with those of the server implementation on 100 observations. Their median cosine similarity is above 0.9999 at every budget. The quantization itself changes the actions far more. The success rates measured with the policy on the device and the simulator on a workstation stay within 1.3 points of those on the server.

\textit{Configuration Switch:} A switch in Fig.~\ref{fig:switch} takes about a third of the time of a reload for files on the NVMe drive. Both read from the same weight store. A reload reads the whole configuration again and completes the loading during its first inference. A switch reads only the layers with a different bit-width. These layers typically hold less than half of the data between neighboring budgets. A switch to a larger budget takes longer because more weights have to be read and placed. A change of the task is faster still because it affects only a few layers of the set $R$. A switch requires no additional memory. Its peak stays within the larger budget plus the memory beyond the weights in every model.

\textit{Budget Change between Missions:} We run the three models on the device while the budget falls step by step to its lowest value and rises again. Fig.~\ref{fig:trace} shows the memory of the weights and the latency of each inference. The memory follows each change while the latency stays at the level of Table~\ref{tab:engine}. Every inference except the first after a change stays within 5\% of the median latency of its model over all budgets. The first inference at a new bit-width can take longer because the runtime then tunes its kernels once. The policy runs no inference during a switch. This pause stays below 4~s and falls between two missions while the robot does not act. Adapting the configuration raises the mean success rate over the six budgets by at least 8.8 points in every model compared with a fixed configuration for the lowest budget.

\section{Discussion}
\label{sec:discussion}

The suitable bit-width difference between the action module and the language model differs between the policies. A module-level rule fixes this difference without regard to the sensitivity of either module. Equal average bit-widths reserve memory for the diffusion transformer of GR00T N1.7 although this module contributes only a few percent of the action error. The same balance is harmless in \pio{} because its sensitivities already lead to similar average bit-widths. The unquantized action head and proprioception projector occupy 16\% of the lowest budget of OpenVLA-OFT although only the output layer is sensitive. A module-level rule therefore suits these models only if its reserved memory is small relative to the budget or matches the sensitivity of the module.

The sensitivity score has little influence on the success rate if it is computed at the output of the policy. The allocations based on the action error, the training loss, and the score of SACQ without its rules lead to similar success rates in every model. All three assign 8 bits to the output layer of OpenVLA-OFT and 6 bits to the third language layer of GR00T N1.7. The scores based on the quantization error of the weights leave a sensitive layer at a low precision and fail in one model each. We choose the action error because it is a vector and requires no recorded actions. Its direction allows the reallocation to cancel the errors of different layers. This cancellation accounts for most of the gain at the lowest budget of \pio{}. SACQ measures its score on the quantized policy and thus also captures the higher-order error that our first-order estimate misses at 2 bits. The estimate instead requires only gradients of the original policy.

Several of the most sensitive layers can be identified from the architecture and a single forward pass of the original policy. The input and output projections of the actions lie outside the residual stream and hold at most about 2\% of the weights in the three models. A forward pass gives the magnitude of every residual update relative to the stream and reveals the language layers with massive activations in OpenVLA-OFT and GR00T N1.7. Ranking the remaining layers requires the gradients because this magnitude has a rank correlation of only 0.36 with the contributions in the language model of \pio{}.

The success rate reacts less to quantization than the actions do because the policy observes the scene again after every chunk and corrects a part of the accumulated error. A shorter execution horizon nearly eliminates the loss of the framework in \pio{} although the error of each action is unchanged. The final score of agents based on quantized language models has been reported to mask errors in a similar way~\cite{jang2026flat}. The action error increases with every reduction of the bit-width and therefore responds at larger budgets than the success rate.

The marginal gain in success rate per unit of memory depends strongly on the budget. Adding 69~MB to a budget of 590~MB raises the success rate of GR00T N1.7 by more than 40 points while adding 528~MB to a budget of 790~MB raises it by only about 2 points. Dividing the device memory among several functions therefore requires the success rate of the policy as a function of the budget. The action error could provide this function without a closed-loop evaluation at every budget. An isotonic regression fitted to the 8-bit model and five other configurations predicts the success rate of about three quarters of the remaining configurations of the same model within 5 points. The selection of these configurations is left for future work.

The latency of the runtime is consistent across the budgets. The allocation problem therefore contains no execution time and the server can compute one configuration per budget in advance. The robot can then execute the same number of actions per inference at every budget and a GPU scheduler can assume a single execution time for the policy. An allocation for a runtime with a bit-dependent latency would need the latency of every layer measured on the target device~\cite{hawqv3}.

The framework has several limitations. It covers policies that generate a chunk of continuous actions because the selection of discrete action tokens is not differentiable. The action error excludes absolute commands such as the gripper state. The allocations are evaluated only with scalar quantizers. The first-order sensitivities underestimate the accumulation of small errors over many layers. The latency was measured only on the Jetson AGX Orin. All three models are fine-tuned on the same benchmark of simulated manipulation tasks. The transfer of the results to a physical robot remains to be shown.

\section{Conclusion}
\label{sec:conclusion}
This paper presented a budget-adaptive deployment framework that fits a VLA policy to a changing memory budget on an embedded device. The characterization of three VLA models showed that the most sensitive layers lie in different modules and that action modules with the same function can require different precision. The magnitude of the residual updates relative to the residual stream accounts for this difference. The framework therefore allocates the bit-widths across all layers by their first-order contribution to the accumulated action error and applies no module-level rule. This allocation requires only the original policy and its observations. The co-designed runtime keeps the inference time of the policy consistent across budgets and switches between them by replacing only the changed layers.

The evaluation showed that one allocation method is effective in models with different precision requirements of their action modules. The success rate of the framework falls later and less on average than with the prior allocations as the budget tightens. The choice among sensitivity scores at the output of the policy matters little while the suitable module-level rule changes with the model and the budget. The runtime executes the same configurations on the Jetson AGX Orin with a consistent latency and nearly the same success rate as on the server. The framework thus allows the policy to release and reclaim memory as a software-defined robot changes its mission. Future work will divide the device memory among several functions based on the success rate at each budget.

\section*{Acknowledgment}
This work was supported by the IITP grant funded by the Korea government (MSIT) (No.~RS-2024-00339187, Core Technology Development of On-device Robot Intelligence SW Platform). AI-assisted tools (Claude) were used to implement the prototype and the analysis code under the direction of the authors and to polish the text, which is based on a draft by the authors. The research design, the judgment of the results, and all decisions on the method and the experiments were made by the authors.

\bibliographystyle{IEEEtran}
\bibliography{refs}

\end{document}